\documentclass[conference]{IEEEtran}
\IEEEoverridecommandlockouts
\usepackage{cite}
\usepackage{amsmath,amssymb,amsfonts}
\usepackage{algorithmic}
\usepackage{graphicx}
\usepackage{textcomp}
\usepackage{xcolor}
\usepackage{booktabs}
\usepackage{multirow}
\usepackage{array}
\usepackage{url}
\usepackage{tikz}
\usetikzlibrary{positioning,calc,arrows.meta}
\def\BibTeX{{\rm B\kern-.05em{\sc i\kern-.025em b}\kern-.08em
    T\kern-.1667em\lower.7ex\hbox{E}\kern-.125emX}}

\makeatletter
\newcommand{\linebreakand}{%
  \end{@IEEEauthorhalign}
  \hfill\mbox{}\par
  \mbox{}\hfill\begin{@IEEEauthorhalign}
}
\makeatother

\begin{document}

\title{SinhalaLM: A Compute-Efficient Language Model\\Trained from Scratch for Sinhala
}

\author{\IEEEauthorblockN{Chamara Vishwajith}
\IEEEauthorblockA{\textit{Dept. of Electrical and Information Engineering} \\
\textit{University of Ruhuna}, Sri Lanka \\
rajapaksha\_rmcv\_e23@engug.ruh.ac.lk}
\and
\IEEEauthorblockN{Kalupahana Liyanage Kushan Sudheera}
\IEEEauthorblockA{\textit{Dept. of Electrical and Information Engineering} \\
\textit{University of Ruhuna}, Sri Lanka \\
kushan@eie.ru.ac.lk}
\linebreakand
\IEEEauthorblockN{Dineth Jayakody}
\IEEEauthorblockA{\textit{Department of Computer Science} \\
\textit{Old Dominion University}, USA \\
djaya003@odu.edu}
}

\IEEEpubid{\makebox[\columnwidth]{979-8-3195-4119-2/26/\$31.00~\copyright2026 IEEE \hfill}
\hspace{\columnsep}\makebox[\columnwidth]{\hfill Accepted version. Presented at SLAAI-ICAI 2026.}}

\maketitle

\begin{abstract}
Mainstream multilingual Large Language Models (LLMs) still offer limited support for low-resource languages such as Sinhala. We present SinhalaLM, a 32.85M-parameter decoder-only language model trained from scratch on a Sinhala corpus using a compute-aware sizing heuristic. We compare it, under a matched protocol, with SinLlama, a continually pretrained Llama-3-8B adaptation for Sinhala, on the three text-classification benchmarks of the original SinLlama study (sentiment, news category, writing style) and on a Sinhala question-answering (QA) task for which we additionally fine-tune SinLlama. Zero-shot results for Gemma-2-2B-Instruct and GPT-4o-mini situate SinhalaLM relative to widely used off-the-shelf models. Under our protocol, fine-tuned SinhalaLM outperforms the evaluated baselines on all three classification benchmarks; compared with fine-tuned SinLlama, its unweighted mean accuracy and macro-F1 across tasks are higher by 24.27 and 30.19 percentage points, with leads outside the 95\% confidence intervals on every task. On QA, SinhalaLM achieves higher mean semantic similarity and ROUGE-L than all baselines while responding about 17 times faster than fine-tuned SinLlama on our hardware. Because the systems differ in size, adaptation method and training data, the results compare practical deployment options rather than isolating any single design choice. These results demonstrate the feasibility of compact, from-scratch Sinhala models.
\end{abstract}

\begin{IEEEkeywords}
Sinhala, low-resource languages, large language models, from-scratch pretraining, question answering, text classification
\end{IEEEkeywords}

\section{Introduction}
LLMs have revolutionized natural language processing, ranging from classification to open-ended generation. However, the rewards of this progress are not evenly distributed: languages with abundant digital text and commercial incentive receive most of the pretraining attention, while low-resource languages (LRLs) such as Sinhala, spoken by over 20 million people in Sri Lanka, remain a marginal consideration when designing major open-source LLMs~\cite{b7}.

A common strategy for extending LLM capabilities to an under-served language is to continually pretrain an existing large multilingual model, such as Llama-3-8B~\cite{b2}, on target-language text, optionally extending its tokenizer vocabulary, as demonstrated for Sinhala by SinLlama~\cite{b1}. An alternative strategy, and the focus of this paper, is to train a compact model from scratch on a target-language corpus.

This is of practical importance. Continual pretraining of an 8-billion-parameter model requires substantial GPU memory and incurs high inference costs, and commercial LLMs incur per-query cost and latency. A small from-scratch model is much cheaper to train and deploy, but whether it can reach usable quality for a morphologically rich, low-resource language such as Sinhala is not established. SinLlama's own evaluation~\cite{b1} covers three classification benchmarks but not generative question answering, and Sinhala remains under-served in NLP tooling~\cite{b5}, with Sinhala QA datasets only recently appearing~\cite{b6}.

We therefore ask: (RQ1) To what extent can a compact, from-scratch decoder-only model achieve effective Sinhala language modeling under resource constraints? (RQ2) How does it perform relative to a much larger continually pretrained Sinhala LLM (SinLlama) and to general-purpose zero-shot LLMs (Gemma-2-2B-Instruct, GPT-4o-mini) under a shared classification and QA protocol?

\IEEEpubidadjcol
The main contributions of this paper are as follows:
\begin{itemize}
\item We introduce SinhalaLM, an open, from-scratch decoder-only transformer for Sinhala, sized to match the available pretraining data budget, whose small size allows full fine-tuning of all parameters on a single GPU instead of low-rank adapter updates~\cite{b4}.
\item We reproduce SinLlama~\cite{b1} and evaluate both models under an identical protocol on all three of SinLlama's classification benchmarks, and further fine-tune SinLlama on a Sinhala QA dataset for a generative comparison.
\item We additionally evaluate Gemma-2-2B-Instruct~\cite{b10} and GPT-4o-mini~\cite{b11} zero-shot on the same benchmarks as off-the-shelf reference points.
\item We report latency and resource efficiency, together with confidence intervals, an explicit statement of comparison fairness, and a discussion of data-contamination risks, giving practitioners a cost-aware and appropriately qualified basis for judging the from-scratch, small-model approach.
\end{itemize}
A systematic multi-strategy comparison across several low-resource languages is left to future work.

The remainder of this paper is organized as follows. Section~II reviews prior work, Section~III presents the SinhalaLM architecture, Section~IV describes the experimental setup, comparison fairness, data contamination and results, Section~V discusses the findings, computational cost, evaluation reliability and limitations, and Section~VI concludes the paper.

\section{Related Work}
\subsection{Large Language Models and Low-Resource Languages}
The rapid development of NLP has been propelled by transformer-based LLMs~\cite{b3}. Open models such as Llama-3~\cite{b2} and Mistral are popular adaptation targets, while Gemma-2~\cite{b10} and GPT-4o-mini~\cite{b11} are widely used off-the-shelf. Empirical studies have shown that, despite multilingual promises, such models systematically under-perform on LRLs, particularly for those with limited pretraining representation and non-Latin scripts~\cite{b7}. For Sinhala specifically, a comprehensive survey of publicly available tools and research highlights that the language remains comparatively resource-poor in NLP terms despite its large speaker base~\cite{b5}.

\subsection{Continual Pretraining as a Benchmark Model}
Continual pretraining extends an existing LLM to a new language via further self-supervised training, optionally with tokenizer-vocabulary expansion~\cite{b1}, at the risk of catastrophic forgetting. SinLlama~\cite{b1} applies this method to Sinhala by continually pretraining Llama-3-8B on a cleaned corpus of 10.7 million sentences, and its original evaluation fine-tunes the resulting model on three Sinhala classification benchmarks: sentiment analysis, news-category classification, and writing-style classification. Large-scale joint multilingual training, as in MaLA-500 and Aya, yields large models that are hard to deploy in resource-constrained settings.

\subsection{Question Answering for Low-Resource Languages}
Unlike text classification, question answering has received comparatively less attention for Sinhala. A recently published Sinhala QA dataset, translated from SQuAD and evaluated using monolingual, cross-lingual, and multilingual deep-learning approaches, demonstrates both the growing interest in the task and the continued scarcity of native evaluation resources~\cite{b6}. This scarcity motivates our use of an instruction-style Sinhala QA dataset~\cite{b8} designed to evaluate generative capability rather than only classification-based performance.

\section{Proposed Method}
\subsection{System Overview}
We build SinhalaLM through a from-scratch pretraining and fine-tuning pipeline for Sinhala, and evaluate it on a four-task suite: sentiment analysis, news-category classification, writing-style classification, and question answering. SinLlama~\cite{b1} is reproduced by us on all four tasks, and Gemma-2-2B-Instruct and GPT-4o-mini are evaluated zero-shot on the same test sets, so every reported number comes from our own runs.

\begin{table*}[t]
\caption{SinhalaLM Design Choices Compared With the Reproduced SinLlama Baseline and the Zero-Shot Baselines (Comparison Regimes)}
\label{tab:design}
\centering
\footnotesize
\setlength{\tabcolsep}{3.5pt}
\begin{tabular}{>{\raggedright\arraybackslash}p{2.1cm}>{\raggedright\arraybackslash}p{3.6cm}>{\raggedright\arraybackslash}p{3.9cm}>{\raggedright\arraybackslash}p{3.2cm}>{\raggedright\arraybackslash}p{2.9cm}}
\toprule
\textbf{Aspect} & \textbf{SinhalaLM (this work)} & \textbf{SinLlama~\cite{b1} (reproduced by us)} & \textbf{Gemma-2-2B-Instruct~\cite{b10}} & \textbf{GPT-4o-mini~\cite{b11}}\\
\midrule
Base model & Inspired by, built upon, and improved from the basic GPT model & Llama-3-8B, publicly released checkpoint from~\cite{b1} & Gemma-2 2B, instruction-tuned & Proprietary (API)\\
Parameter count & 32.85M & 8B (approx. 240$\times$ larger) & 2B & Undisclosed\\
Tokenizer & Custom BPE trained from scratch, 15K vocabulary & Llama-3 tokenizer, vocabulary-extended for Sinhala & Gemma tokenizer & Undisclosed\\
Pretraining data & $\sim$304M Sinhala tokens & 10.7M Sinhala sentences (continual pretraining on top of Llama-3) & General multilingual; not Sinhala-specific & Undisclosed\\
Language adaptation & From-scratch pretraining (Sinhala only) & Continual pretraining, extended vocabulary & None & None\\
Fine-tuning method & Full fine-tuning (all weights) & LoRA~\cite{b4}; zero-shot base also reported & Zero-shot only & Zero-shot only\\
Tasks evaluated & \multicolumn{4}{l}{Sentiment, news category, writing style, QA --- identical test sets and metrics for all systems (SinLlama reproduced by us)}\\
\bottomrule
\end{tabular}
\end{table*}

\subsection{SinhalaLM Architecture}
SinhalaLM is a decoder-only transformer with a few architectural and systems-level differences from the vanilla GPT baseline that are designed to better utilize available GPU compute and improve length generalization. Each of the $L$ blocks first applies RMSNorm and causal self-attention, then adds the attention output to the block input through a residual connection. A second RMSNorm is followed by the gated feed-forward network, whose output is added through another residual connection. This pre-normalized structure supports stable optimization while preserving information flow through the model.

\textbf{Components.} RMSNorm replaces LayerNorm at both sublayer entries and the final output, avoiding mean-centering overhead. Rotary Position Embeddings (RoPE) on the query and key projections replace learned absolute positions. Causal multi-head self-attention uses a fused scaled-dot-product (Flash Attention) kernel, avoiding materialization of the $T\times T$ attention matrix. The feed-forward sub-layer uses a SwiGLU gated activation instead of a ReLU MLP, and weight tying shares the token-embedding and output-head parameters. Training uses bfloat16 mixed precision with gradient accumulation, and the model graph is compiled ahead of time for operation fusion.

\textbf{Tokenizer and data pipeline.} A custom byte-pair-encoding (BPE) tokenizer is trained through a streaming, multi-process word-frequency pass over the raw corpus (never fully materialized in memory) followed by iterative greedy merges. The corpus is pre-encoded once into a memory-mapped binary token cache, from which batches are drawn by random-offset sampling with a pinned-memory, prefetching loader, so training scales beyond system RAM.

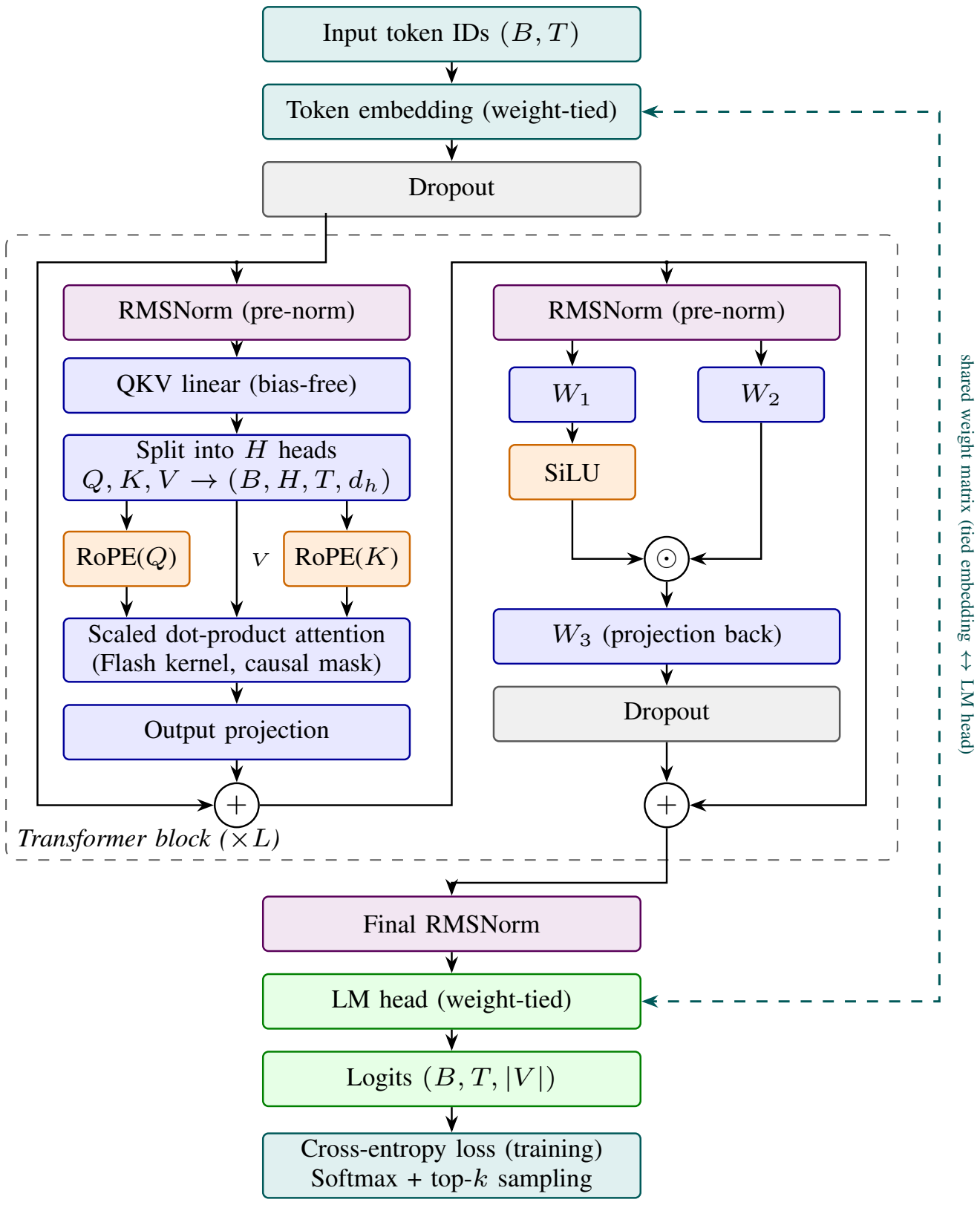
\begin{figure}[t]
\centering
\resizebox{\columnwidth}{!}{\begin{tikzpicture}[
  font=\scriptsize, >={Stealth[length=1.6mm]}, yscale=0.87,
  box/.style={draw, rounded corners=1.5pt, align=center, minimum height=5.2mm, inner sep=1.6pt, line width=0.5pt},
  io/.style={box, fill=teal!12, draw=teal!70!black},
  nrm/.style={box, fill=violet!10, draw=violet!70!black},
  lin/.style={box, fill=blue!9, draw=blue!60!black},
  act/.style={box, fill=orange!14, draw=orange!80!black},
  drp/.style={box, fill=gray!12, draw=gray!70!black},
  hd/.style={box, fill=green!10, draw=green!50!black},
  op/.style={draw, circle, inner sep=0pt, minimum size=4.2mm, fill=white, line width=0.5pt},
  ar/.style={->, line width=0.5pt},
]
% ---------- input stem ----------
\node[io, minimum width=36mm] (in) at (0,0) {Input token IDs $(B,T)$};
\node[io, minimum width=36mm] (emb) at (0,-0.85) {Token embedding (weight-tied)};
\node[drp, minimum width=36mm] (d0) at (0,-1.7) {Dropout};
% ---------- attention branch (left) ----------
\def\xL{-2.05}\def\xR{2.05}
\node[nrm, minimum width=33mm] (ln1) at (\xL,-3.05) {RMSNorm (pre-norm)};
\node[lin, minimum width=33mm] (qkv) at (\xL,-3.85) {QKV linear (bias-free)};
\node[lin, minimum width=33mm] (split) at (\xL,-4.75) {Split into $H$ heads\\$Q,K,V \rightarrow (B,H,T,d_h)$};
\node[act, minimum width=12mm] (rq) at (\xL-1.05,-5.75) {RoPE($Q$)};
\node[act, minimum width=12mm] (rk) at (\xL+1.05,-5.75) {RoPE($K$)};
\node[lin, minimum width=33mm] (sdpa) at (\xL,-6.75) {Scaled dot-product attention\\(Flash kernel, causal mask)};
\node[lin, minimum width=33mm] (oproj) at (\xL,-7.65) {Output projection};
\node[op] (add1) at (\xL,-8.45) {$+$};
% ---------- feed-forward branch (right) ----------
\node[nrm, minimum width=33mm] (ln2) at (\xR,-3.05) {RMSNorm (pre-norm)};
\node[lin, minimum width=12mm] (w1) at (\xR-0.9,-3.95) {$W_1$};
\node[lin, minimum width=12mm] (w2) at (\xR+0.9,-3.95) {$W_2$};
\node[act, minimum width=12mm] (silu) at (\xR-0.9,-4.8) {SiLU};
\node[op] (mul) at (\xR,-5.75) {$\odot$};
\node[lin, minimum width=33mm] (w3) at (\xR,-6.6) {$W_3$ (projection back)};
\node[drp, minimum width=33mm] (d1) at (\xR,-7.45) {Dropout};
\node[op] (add2) at (\xR,-8.45) {$+$};
% ---------- head ----------
\node[nrm, minimum width=36mm] (fn) at (0,-9.75) {Final RMSNorm};
\node[hd, minimum width=36mm] (lm) at (0,-10.6) {LM head (weight-tied)};
\node[hd, minimum width=36mm] (lg) at (0,-11.45) {Logits $(B,T,|V|)$};
\node[io, minimum width=36mm] (loss) at (0,-12.4) {Cross-entropy loss (training)\\Softmax + top-$k$ sampling};
% ---------- block frame ----------
\draw[dashed, rounded corners=3pt, gray!70!black] (-4.25,-2.2) rectangle (4.25,-9.05);
\node[anchor=south west, font=\scriptsize\itshape, inner sep=1.5pt] at (-4.2,-9.03) {Transformer block ($\times L$)};
% ---------- arrows: stem ----------
\draw[ar] (in) -- (emb);
\draw[ar] (emb) -- (d0);
\coordinate (j1) at (\xL,-2.5);
\draw[line width=0.5pt] (-1.2,-1.7) ++(0,-0.26) -- (-1.2,-2.5) -- (j1);
\draw[ar] (j1) -- (ln1);
% residual 1 (left edge)
\draw[ar] (j1) -| (-3.95,-8.45) -- (add1.west);
\fill (j1) circle (0.6pt);
% attention chain
\draw[ar] (ln1) -- (qkv);
\draw[ar] (qkv) -- (split);
\draw[ar] (split.south -| rq) -- (rq);
\draw[ar] (split.south -| rk) -- (rk);
\draw[ar] (split.south) -- node[right=0.2pt, font=\tiny]{$V$} (sdpa.north);
\draw[ar] (rq) -- (rq |- sdpa.north);
\draw[ar] (rk) -- (rk |- sdpa.north);
\draw[ar] (sdpa) -- (oproj);
\draw[ar] (oproj) -- (add1);
% from add1 up the centre gap to the FFN branch
\coordinate (j2) at (\xR,-2.5);
\draw[line width=0.5pt] (add1.east) -- (0,-8.45) |- (j2);
\draw[ar] (j2) -- (ln2);
\fill (j2) circle (0.6pt);
% residual 2 (right edge)
\draw[ar] (j2) -| (3.95,-8.45) -- (add2.east);
% FFN chain
\draw[ar] (ln2.south -| w1) -- (w1);
\draw[ar] (ln2.south -| w2) -- (w2);
\draw[ar] (w1) -- (silu);
\draw[ar] (silu) |- (mul.west);
\draw[ar] (w2) |- (mul.east);
\draw[ar] (mul) -- (w3);
\draw[ar] (w3) -- (d1);
\draw[ar] (d1) -- (add2);
% exit block
\draw[ar] (add2.south) |- (0,-9.3) -- (fn.north);
% head chain
\draw[ar] (fn) -- (lm);
\draw[ar] (lm) -- (lg);
\draw[ar] (lg) -- (loss);
% ---------- weight tying ----------
\draw[<->, dashed, teal!70!black, line width=0.6pt] (emb.east) -- (4.65,-0.85) -- (4.65,-10.6) -- (lm.east);
\node[rotate=-90, font=\tiny, text=teal!60!black, anchor=south] at (4.7,-5.7) {shared weight matrix (tied embedding $\leftrightarrow$ LM head)};
\end{tikzpicture}}
\caption{Detailed internal architecture of a single SinhalaLM decoder block, expanded to show the query/key/value split, per-head RoPE application, the fused Flash-Attention kernel, both residual connections, and the three-projection SwiGLU feed-forward path. The dashed teal arrow indicates weight tying between the token-embedding matrix and the language-modeling head.}
\label{fig:arch}
\end{figure}

Fig.~\ref{fig:arch} shows the block stack; Table~\ref{tab:config} lists the configuration.

\subsection{Model Configuration}
Given a pretraining corpus of approximately 304 million tokens, we configured SinhalaLM with 32.85 million parameters ($n_{\text{embd}}=512$, $n_{\text{head}}=8$, $n_{\text{layer}}=8$, block size $=512$) and a vocabulary of 15,000 BPE tokens.

\subsection{Complexity Analysis}
The cost of one pretraining step is $O(B\cdot T\cdot n_{\text{embd}}^2\cdot L)$, where $B$ is batch size and $T$ is sequence length. The fused attention kernel reduces the practical memory footprint from $O(T^2)$ to $O(T)$ per head. SinhalaLM has approximately 240$\times$ fewer parameters than SinLlama's 8B-parameter backbone~\cite{b1} (8B\,/\,32.85M $\approx$ 243.5), motivating the latency comparison in Section~IV.

\section{Experimental Setup, Results, and Analysis}
\subsection{Hardware and Software}
All pretraining and fine-tuning was performed on a single NVIDIA GeForce RTX 5090 GPU (33.7\,GB VRAM) using \texttt{torch.bfloat16} precision and 30 data-loading workers. The pretraining codebase follows the nanoGPT-style implementation pattern, adapted for a Sinhala BPE tokenizer trained with \texttt{tiktoken}. Gemma-2-2B-Instruct~\cite{b10} was evaluated locally as a Hugging Face (hf) backend model; GPT-4o-mini~\cite{b11} was evaluated through the OpenAI API backend.

\subsection{Datasets}
\textbf{Pretraining corpus:} A cleaned corpus of $\sim$304\,M tokens derived from the Sinhala Text Dataset~\cite{b9}, a source distinct from the downstream benchmark datasets (see Section IV-G).

\textbf{Classification:} We use the same three Hugging Face benchmarks evaluated by SinLlama~\cite{b1}: (i) the sentiment dataset, with NEGATIVE, NEUTRAL, and POSITIVE labels (1,810 test examples); (ii) the news-category dataset, with POLITICAL, BUSINESS, TECHNOLOGY, SPORTS, and ENTERTAINMENT labels (333 test examples); and (iii) the writing-style dataset, whose label feature provides ACADEMIC, BLOG, CREATIVE, and NEWS (905 test examples). For writing style, we shuffle once with seed 42 and use an 80/10/10 train/validation/test split; the class names and numeric mapping are read directly from the dataset rather than hardcoded. The sentiment and news-category experiments use their fixed reproducible splits.

\textbf{Question answering:} We use the instruction-style Sinhala Question Answer Pairs dataset hosted on Hugging Face~\cite{b8}. All four systems are evaluated on the same 1,000-sample QA test set.

\subsection{Training Configuration}
Table~\ref{tab:config} summarizes pretraining and fine-tuning hyperparameters for SinhalaLM. With only 32.85M parameters, SinhalaLM is fully fine-tuned on a single GPU. Unlike LoRA, which freezes the backbone and learns low-rank adapter updates, full fine-tuning optimizes every weight and yields one self-contained model without adapter weights; it needs more training memory, which SinhalaLM's size makes affordable, whereas SinLlama continues to use LoRA fine-tuning~\cite{b4} following the protocol of its original release~\cite{b1}.

\begin{table}[t]
\caption{SinhalaLM Pretraining and Fine-Tuning Configuration}
\label{tab:config}
\centering
\scriptsize
\setlength{\tabcolsep}{3pt}
\begin{tabular}{@{}lc|lc@{}}
\toprule
\textbf{Parameter} & \textbf{Value} & \textbf{Parameter} & \textbf{Value}\\
\midrule
Parameters & 32.85M & Pretrain iterations & 150,000\\
$n_{\text{embd}}$/$n_{\text{head}}$/$n_{\text{layer}}$ & 512/8/8 & Warm-up iterations & 3,000\\
Block size & 512 & Peak / min.\ LR & $3{\times}10^{-4}$ / $3{\times}10^{-5}$\\
Vocabulary & 15,000 (BPE) & Weight decay & 0.15\\
Dropout & 0.2 & FT batch (accum.) & 8 (8)\\
Pretrain batch (accum.) & 32 (4), eff.\ 128 & FT epochs / peak LR & 3 / $1{\times}10^{-4}$\\
\bottomrule
\end{tabular}
\end{table}

\subsection{Prompt Template}
\begin{figure}[t]
\centering
\includegraphics[width=0.62\columnwidth]{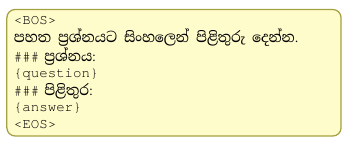}
\caption{Sinhala QA prompt template used for supervised fine-tuning.}
\label{fig:prompt}
\end{figure}

SinhalaLM follows an Alpaca-style supervised fine-tuning format that separates the instruction, question, and expected response with textual markers. Fig.~\ref{fig:prompt} shows the Sinhala QA prompt template used in this study. \texttt{\{question\}} and \texttt{\{answer\}} are replaced by each training pair, and start/end tokens enclose each example. Gemma-2-2B-Instruct and GPT-4o-mini instead receive an equivalent Sinhala instruction zero-shot because neither model is fine-tuned in this study. These zero-shot prompts were written by us, and different prompt wording could change the zero-shot baseline scores.

\subsection{Evaluation Metrics and Baseline Protocol}
Semantic similarity is the cosine similarity between OpenAI \texttt{text-embedding-3-large} embeddings of the generated and reference answers. For every task we reproduce SinLlama~\cite{b1} ourselves (base zero-shot and LoRA fine-tuned~\cite{b4}) rather than quoting published numbers; classification prompting follows the Alpaca-style Instruction/Input/Response template. The writing-style instruction was authored for our evaluation rather than quoted from the SinLlama paper, and its category list is generated from the dataset's discovered label names; the same prompt is used for zero-shot inference and LoRA fine-tuning. Because SinLlama's original evaluation did not include question answering~\cite{b1}, we additionally fine-tune SinLlama on the QA dataset ourselves to obtain a generative comparison point. For the two zero-shot baselines we report mean $\pm$ standard deviation for the QA metrics. For classification accuracy we additionally report 95\% Wilson confidence intervals computed from the accuracy and test-set size. Accuracy and macro-F1 are interpreted together, because accuracy alone can hide a model that predicts a single class.

\subsection{Comparison Fairness}
The four systems are not matched in size, adaptation method or pretraining data (Table~\ref{tab:design}). SinhalaLM (32.85M parameters) is pretrained from scratch and fully fine-tuned per task; SinLlama (8B) is LoRA fine-tuned from a continually pretrained Llama-3 backbone; Gemma-2-2B-Instruct and GPT-4o-mini are evaluated zero-shot. Our results therefore compare practical deployment options under a shared test protocol. They do not isolate the effect of any single design choice such as model size, from-scratch pretraining, or full fine-tuning versus LoRA. The zero-shot baselines show off-the-shelf behaviour and should not be read as upper bounds on what those models could achieve if fine-tuned for Sinhala. What is matched is the evaluation: all four systems are scored on identical test sets (1,810 sentiment, 333 news-category, 905 writing-style and 1,000 QA examples) with identical metrics. The amount of hyperparameter tuning, however, was not equalised across models.

\subsection{Data Contamination}
SinhalaLM is pretrained on a Sinhala corpus (about 304M tokens) that is distinct from the downstream benchmark datasets, but we have not yet run an explicit overlap analysis between the corpus and the test sets, so partial overlap between public Sinhala text sources cannot be excluded. For fine-tuning, sentiment and news-category use their fixed splits and writing style uses our seeded 80/10/10 split; within-dataset near-duplicates, which are possible in news and QA data, could inflate the scores of fully fine-tuned models. Likewise, the pretraining data of Llama-3, Gemma-2 and GPT-4o-mini are not fully disclosed, and exposure of those models to the public benchmarks is possible; this is more likely to inflate the baselines than SinhalaLM, but we do not claim the effect is zero. Gaps between fine-tuned SinhalaLM and the baselines should be read with these limitations in mind.

\begin{table*}[t]
\caption{Text Classification Performance Across Three Sinhala Benchmarks (\%). SinLlama$^{*}$ Results Were Recalculated by Us Under the Matched Protocol. Gemma-2-2B-Instruct and GPT-4o-mini Are Zero-Shot. 95\% Wilson Confidence Intervals for Accuracy; Each Fine-Tuned Result Is a Single Run.}
\label{tab:cls}
\centering
\footnotesize
\begin{tabular}{@{}l@{\hspace{4pt}}lccccc@{}}
\toprule
\textbf{Dataset (classes, random baseline)} & \textbf{Model} & \textbf{Accuracy} & \textbf{95\% CI (Acc.)} & \textbf{Precision} & \textbf{Recall} & \textbf{Macro-F1}\\
\midrule
\multirow{6}{*}{Sentiment analysis (3-class, 33.3\%)}
& SinhalaLM -- FT & \textbf{66.91} & 64.7--69.0 & 67.24 & 66.02 & \textbf{66.34}\\
& SinhalaLM -- zero-shot & 45.30 & 43.0--47.6 & 15.10 & 33.33 & 20.79\\
& SinLlama -- FT$^{*}$~\cite{b1} & 49.45 & 47.2--51.8 & 62.15 & 39.77 & 35.33\\
& SinLlama -- zero-shot$^{*}$~\cite{b1} & 41.05 & 38.8--43.3 & 32.54 & 35.65 & 30.55\\
& Gemma-2-2B-Instruct -- zero-shot~\cite{b10} & 41.99 & 39.7--44.3 & 52.43 & 49.59 & 39.90\\
& GPT-4o-mini -- zero-shot~\cite{b11} & 59.89 & 57.6--62.1 & 69.83 & 66.68 & 61.40\\
\midrule
\multirow{6}{*}{News-category classification (5-class, 20.0\%)}
& SinhalaLM -- FT & \textbf{84.68} & 80.4--88.2 & 84.62 & 83.09 & \textbf{83.73}\\
& SinhalaLM -- zero-shot & 31.53 & 26.8--36.7 & 6.31 & 20.00 & 9.59\\
& SinLlama -- FT$^{*}$~\cite{b1} & 57.36 & 52.0--62.6 & 79.02 & 60.65 & 55.00\\
& SinLlama -- zero-shot$^{*}$~\cite{b1} & 21.62 & 17.5--26.4 & 18.40 & 17.46 & 13.27\\
& Gemma-2-2B-Instruct -- zero-shot~\cite{b10} & 24.62 & 20.3--29.5 & 23.17 & 23.12 & 19.86\\
& GPT-4o-mini -- zero-shot~\cite{b11} & 32.73 & 27.9--37.9 & 26.82 & 26.83 & 26.08\\
\midrule
\multirow{6}{*}{Writing-style classification (4-class, 25.0\%)}
& SinhalaLM -- FT & \textbf{95.85} & 94.3--97.0 & 95.71 & 95.23 & \textbf{95.45}\\
& SinhalaLM -- zero-shot & 27.16 & 24.4--30.1 & 6.79 & 25.00 & 10.68\\
& SinLlama -- FT$^{*}$~\cite{b1} & 67.83 & 64.7--70.8 & 82.43 & 53.13 & 64.62\\
& SinLlama -- zero-shot$^{*}$~\cite{b1} & 27.74 & 24.9--30.7 & 22.36 & 21.59 & 18.75\\
& Gemma-2-2B-Instruct -- zero-shot~\cite{b10} & 57.02 & 53.8--60.2 & 55.54 & 51.51 & 51.15\\
& GPT-4o-mini -- zero-shot~\cite{b11} & 67.51 & 64.4--70.5 & 57.14 & 57.44 & 56.67\\
\bottomrule
\end{tabular}
\end{table*}

\begin{table*}[t]
\caption{Question-Answering Performance ($n=1000$). SinhalaLM/SinLlama Values Are Mean / Median; SinLlama$^{*}$ Was Fine-Tuned by Us on QA. Gemma-2-2B-Instruct and GPT-4o-mini Are Zero-Shot, Reported as Mean $\pm$ Std (No Median). SinhalaLM Response Length Is in Tokens, Whereas the Other Models Use Characters, So Lengths Are Not Directly Comparable. Speed-up Is SinhalaLM's Mean-Latency Advantage; GPT-4o-mini Latency Includes API Network Overhead.}
\label{tab:qa}
\centering
\footnotesize
\begin{tabular}{lccccc}
\toprule
\textbf{Model} & \textbf{Sem.\ Sim.} & \textbf{ROUGE-L} & \textbf{Resp.\ Len.} & \textbf{Lat.\ (s)} & \textbf{SinhalaLM speed-up}\\
\midrule
SinhalaLM -- FT & \textbf{0.514} / 0.492 & \textbf{0.308} / 0.262 & 320.98 / 400.5 (tok.) & \textbf{0.349} / 0.309 & --\\
SinLlama -- FT$^{*}$~\cite{b1} & 0.380 / 0.375 & 0.166 / 0.126 & 678.05 / 688.0 (chars) & 5.906 / 5.902 & 16.9$\times$\\
Gemma-2-2B-Instruct -- ZS~\cite{b10} & 0.395 $\pm$ 0.143 & 0.223 $\pm$ 0.097 & 255.8 (chars) & 1.814 & 5.2$\times$\\
GPT-4o-mini -- ZS~\cite{b11} & 0.432 $\pm$ 0.157 & 0.208 $\pm$ 0.104 & 363.3 (chars) & 3.112 & 8.9$\times$ (API)\\
\bottomrule
\end{tabular}
\vspace{-5pt}
\end{table*}

\subsection{Results and Analysis}
\subsubsection{Text Classification}
As Table~\ref{tab:cls} shows, fine-tuned SinhalaLM leads by a wide margin across all three classification tasks. On writing style, it achieves 95.85\% accuracy and 95.45\% macro-F1, compared with 67.83\% and 64.62\% for fine-tuned SinLlama. Its accuracy confidence interval does not overlap with that of fine-tuned SinLlama or GPT-4o-mini on any task, including the smallest test set (news category, \mbox{$n=333$}: 80.4--88.2\% vs. 52.0--62.6\% and 27.9--37.9\%), so the lead is well outside sampling noise; run-to-run variance (seed, data order) is, however, not captured by these intervals. Averaged without weighting across the three tasks, SinhalaLM's accuracy and macro-F1 exceed fine-tuned SinLlama's by 24.27 and 30.19 points. LoRA fine-tuning nevertheless improves SinLlama over its zero-shot baseline on all three tasks, with the largest gain occurring on writing style. SinhalaLM's zero-shot (pretrained, not fine-tuned) numbers are near the random baseline on all three tasks, confirming that its classification ability is acquired during full fine-tuning. The gap between accuracy and macro-F1 illustrates why both are needed: zero-shot SinhalaLM reaches 45.30\% accuracy on sentiment but only 20.79\% macro-F1 and 33.33\% macro-recall, indicating that it predicts a single class.

Among the zero-shot models, GPT-4o-mini is the strongest, reaching 59.89\% accuracy / 61.40\% macro-F1 on sentiment and 67.51\% / 56.67\% on writing style, comfortably above zero-shot SinLlama and Gemma-2-2B-Instruct, and also above zero-shot SinLlama on news category (32.73\% vs.\ 21.62\% accuracy); Gemma-2-2B-Instruct generally lies between zero-shot SinLlama and GPT-4o-mini. NEUTRAL is the weakest sentiment class, POLITICAL and BUSINESS are the most confusable news categories (SPORTS the easiest), and BLOG and CREATIVE are the most confusable writing styles.

\subsubsection{Question Answering}
On the 1,000-sample QA test set (Table~\ref{tab:qa}), with SinLlama fine-tuned by us on the same QA training data using the LoRA protocol of~\cite{b1}, SinhalaLM achieves higher mean semantic similarity and ROUGE-L than fine-tuned SinLlama and than both zero-shot LLMs, while responding about 17 times faster than fine-tuned SinLlama and several times faster than either zero-shot LLM in our setup. SinhalaLM's mean semantic similarity (0.514) exceeds fine-tuned SinLlama's 0.380, while its mean ROUGE-L (0.308) is nearly twice SinLlama's 0.166. These gains indicate that SinhalaLM's answers agree more closely with the reference answers in meaning and content; they are not a direct measure of factual correctness (Section V-C). For SinhalaLM, mean and median differ (similarity 0.514 / 0.492; ROUGE-L 0.308 / 0.262), indicating a right-skewed score distribution.

Against the zero-shot LLMs, SinhalaLM's advantage is moderate but consistent: its mean semantic similarity of 0.514 exceeds GPT-4o-mini's 0.432 $\pm$ 0.157 by 0.082 (about half of that model's per-item standard deviation) and Gemma-2-2B-Instruct's 0.395 $\pm$ 0.143 by 0.119, and its ROUGE-L of 0.308 exceeds Gemma's 0.223 $\pm$ 0.097 and GPT-4o-mini's 0.208 $\pm$ 0.104. SinhalaLM's mean latency is lowest overall, roughly 5$\times$, 9$\times$ and 17$\times$ below Gemma-2-2B-Instruct, GPT-4o-mini and SinLlama (see Section V-B for measurement caveats).

\section{Discussion}
\subsection{Why SinhalaLM Performs Well on Classification and QA}
SinhalaLM's strong classification and QA performance relative to its size is consistent with the intuition that closed-set and semantic-similarity tasks rely more on in-domain fit than raw parameter count. Because SinhalaLM is small, full fine-tuning is affordable and all parameters can specialize to the Sinhala task, whereas SinLlama~\cite{b1} adapts a frozen 8B backbone through low-rank LoRA updates and the zero-shot models receive no Sinhala-specific adaptation. This greater adaptation freedom, together with the absence of adapter-management overhead at deployment, is a practical benefit of training a sufficiently small model from scratch. This does not imply full fine-tuning is universally preferable: LoRA remains far more memory-efficient for very large backbones~\cite{b4} and improves SinLlama substantially over its zero-shot baseline. Because size, pretraining route and adaptation method vary together (Table~\ref{tab:design}), our design cannot attribute SinhalaLM's lead to any one of them; a same-scale controlled comparison (e.g., SinhalaLM with LoRA, or a fully fine-tuned Gemma-2-2B) is needed to separate the effect of full fine-tuning from the from-scratch design. Zero-shot LLMs remain convenient when no fine-tuning budget is available.

\subsection{Computational Cost}
Table~\ref{tab:cost} collects SinhalaLM's training and deployment cost. Pretraining processes 150,000 iterations $\times$ 128 sequences $\times$ 512 tokens; the compute figure is a standard $6ND$ estimate, not a measured value.

\emph{Latency note.} Latencies are per-query means measured on our hardware and settings. GPT-4o-mini was queried through the OpenAI API, so its latency includes network and service overhead and is not directly comparable with local inference; it is reported for context. Latency also depends on output length, and response lengths are reported in tokens for SinhalaLM but in characters for the other models. The speed-ups in Table~\ref{tab:qa} should therefore be read as end-to-end per-query figures for these deployments, not as per-token throughput. SinLlama's latency could be lowered with merged LoRA weights, quantisation or optimised serving, which we did not evaluate. We also did not measure peak VRAM, per-token throughput or monetary cost per query.

\begin{table}[t]
\caption{Computational Cost of SinhalaLM}
\label{tab:cost}
\centering
\scriptsize
\setlength{\tabcolsep}{3pt}
\begin{tabular}{p{2.3cm}p{5.6cm}}
\toprule
\textbf{Item} & \textbf{SinhalaLM}\\
\midrule
Parameters & 32.85M ($\approx$243$\times$ fewer than SinLlama's 8B)\\
Hardware & 1$\times$ RTX 5090 (33.7\,GB), bfloat16, pretraining + fine-tuning\\
Pretraining tokens & $\approx$9.8B processed ($\approx$32 passes over 304M)\\
Pretraining compute & $\approx$1.9$\times10^{18}$ FLOPs ($6ND$ estimate)\\
Fine-tuning & Full FT, 3 epochs, batch 8 $\times$ 8 accum.; no adapters\\
QA latency & 0.349\,s mean / 0.309\,s median per query (local)\\
\bottomrule
\end{tabular}
\end{table}

\subsection{Evaluation Reliability and QA Quality}
ROUGE-L measures surface overlap, and embedding cosine similarity has not been validated against human judgments for Sinhala; semantic similarity can reward topical closeness without factual correctness. Because the QA dataset is instruction-style and only SinhalaLM and SinLlama are fine-tuned on its training split, the QA scores reflect in-domain fit to this dataset's answer style rather than open-domain knowledge, factual reliability or reasoning. Response length is a further confound: SinLlama's answers average 678 characters versus 256 and 363 for the zero-shot models, and length affects both ROUGE-L and embedding similarity. Error categories (fluent but wrong, incomplete, repetitive, off-topic) were not analysed in this version, and the evaluation is metric-only; human evaluation of sampled QA outputs (correctness, fluency, relevance) is a necessary next step.

\subsection{Threats to Validity}
(1) The test sets are of limited size; the confidence intervals in Table~\ref{tab:cls} quantify the sampling uncertainty. (2) Because we reproduce SinLlama ourselves rather than using officially released fine-tuned checkpoints for every task, our SinLlama results may not exactly match those reported in~\cite{b1}; we report our own reproduction consistently to keep the comparison controlled. (3) SinhalaLM's 512-token context window is substantially shorter than SinLlama's, limiting applicability to longer inputs; we leave this to future work. (4) Gemma-2-2B-Instruct and GPT-4o-mini are zero-shot only, so their gap reflects the absence of Sinhala-specific adaptation, not a capability ceiling; their prompts were written by us. (5) SinhalaLM is monolingual, whereas SinLlama inherits multilingual ability from Llama-3; cross-lingual performance is not measured. (6) Hyperparameter-tuning effort was not equalised across models, which could favour either side. (7) Each fine-tuned result is a single run, so seed and data-order variance is not captured by the reported confidence intervals. (8) No explicit overlap check between pretraining data and test sets was performed (Section IV-G).

\section{Conclusion}
We presented SinhalaLM, a compact from-scratch Sinhala language model, and evaluated it against reproduced SinLlama and zero-shot Gemma-2-2B-Instruct and GPT-4o-mini baselines on three classification tasks and QA. SinhalaLM outperforms the evaluated baselines under our protocol while using approximately 240$\times$ fewer parameters than SinLlama, with classification leads outside the 95\% confidence intervals. Because the compared systems differ in size, adaptation and training data, these findings support compact, target-language models as a practical deployment option without implying general superiority over larger models. Future work includes longer contexts, reasoning and long-document tasks, fine-tuning general-purpose LLMs for Sinhala, and alternative tokenization schemes, together with a same-scale controlled comparison (SinhalaLM with LoRA, fully fine-tuned Gemma-2-2B), exact-match and $n$-gram contamination checks with decontaminated test subsets, multi-seed runs, human and error-category evaluation of QA outputs, length-controlled QA metrics, and measurement of peak VRAM, per-token throughput and cost per query.


\begin{thebibliography}{00}
\bibitem{b1} H. W. K. Aravinda, R. Sirajudeen, S. Karunathilake, N. de Silva, S. Ranathunga, and R. Kaur, ``SinLlama---A large language model for Sinhala,'' arXiv:2508.09115, 2025.
\bibitem{b2} A. Grattafiori et al., ``The Llama 3 herd of models,'' arXiv:2407.21783, 2024.
\bibitem{b3} A. Vaswani, N. Shazeer, N. Parmar, J. Uszkoreit, L. Jones, A. N. Gomez, {\L}. Kaiser, and I. Polosukhin, ``Attention is all you need,'' in \textit{Advances in Neural Information Processing Systems}, vol. 30, 2017, pp. 5998--6008.
\bibitem{b4} E. J. Hu, Y. Shen, P. Wallis, Z. Allen-Zhu, Y. Li, S. Wang, L. Wang, and W. Chen, ``LoRA: Low-rank adaptation of large language models,'' in \textit{Proc. Int. Conf. Learn. Representations (ICLR)}, 2022.
\bibitem{b5} N. de Silva, ``Survey on publicly available Sinhala natural language processing tools and research,'' arXiv:1906.02358, 2019.
\bibitem{b6} J. Ranasinghe and R. Weerasinghe, ``Question answering in a low-resource language: Dataset and deep learning adaptations for Sinhala,'' in \textit{Proc. Int. Conf. Deep Learn. Theory Appl. (DeLTA)}, vol. 2627, 2025, pp. 336--352, doi: 10.1007/978-3-032-04339-9\_22.
\bibitem{b7} N. Unjum, S. Evert, K. Sarveswaran, R. Weerasinghe, and N. Jayatilleke, ``LLMs for low-resource languages: A survey,'' \textit{SSRN Electron. J.}, 2025, doi: 10.2139/ssrn.6122026.
\bibitem{b8} C. V. Rajapaksha, ``Sinhala question answer pairs,'' Hugging Face Datasets.
\bibitem{b9} C. V. Rajapaksha, ``Sinhala text dataset,'' Hugging Face Datasets.
\bibitem{b10} Gemma Team, Google DeepMind, ``Gemma 2: Improving open language models at a practical size,'' arXiv:2408.00118, 2024.
\bibitem{b11} OpenAI, ``GPT-4o mini: Advancing cost-efficient intelligence,'' Jul. 18, 2024.
\end{thebibliography}
\end{document}